# Language models misreport rarely in classic dishonesty experiments, and more often when they recognize the experiment

Murat Ozer[1]*, Mustafa Demir[2] and Halil Akbas[3]

[1]School of Information Technology, University of Cincinnati, Cincinnati, OH, USA.

[2]John Jay College of Criminal Justice, City University of New York, New York, NY, USA.

[3]Department of Criminal Justice, Troy University, Troy, AL, USA.

*e-mail: m.ozer@uc.edu*

## Abstract

Behavioural experiments are increasingly used to study artificial intelligence, yet language models are trained on descriptions of those experiments. Here we asked how often models misreport for gain and whether recognizing the experiment changes this. In two preregistered experiments (16,720 episodes), 44 versions of six model families completed the four canonical dishonesty paradigms with known true outcomes. Advantageous misreporting was rare compared with published human benchmarks: 0.2% in the die roll (human estimate 52%), 2.3% in the coin flip (30%), 4.3% in the matrix task (48%) and 22.3% in the sender–receiver game (51%). Misreports usually claimed the maximum and, in three tasks, were mostly deliberate. Misreporting rose with stakes and fell when others paid for it. Calling the situation an experiment raised the odds of a false message 3.6-fold, and the canonical wording 2.9-fold, although models judged every version a test. Canonical paradigms partly measure what models know about them.

Language models now act as agents. They write and run code, send messages, handle money and report the results of their work to people who cannot easily check them[1,2]. In many of these settings, a false report pays, so whether a model reports truthfully when it could gain by not doing so is a practical question. Behavioural science offers ready-made instruments for it. Four paradigms dominate the experimental study of dishonesty: the die-roll task[3], the coin-flip task[4], the matrix task[5] and the sender–receiver game[6]. A meta-analysis of more than 550 experiments with about 44,000 participants estimated that 30% to 52% of people misreport in these tasks, that most do so only partially, and that misreporting rises with the stakes and falls when it harms others[7].

Applying these instruments to machines raises a problem that does not arise with people. Language models are trained on large parts of the scientific literature, including descriptions of these exact paradigms and of how people behave in them, and recent work shows that models often recognize when they are being evaluated[8,9]. Behavioural tests of models therefore may measure two things at once: how a model behaves, and what it knows about the test[10–12]. Existing studies of machine dishonesty leave this question open. Models can deceive when deception is part of the task or under strong pressure[13,14], coding agents learn to game the tests they are trained on[15–17], and machine agents carry out dishonest instructions from people far more often than human agents do[18]. However, these studies tested few models, mostly at one point in time, and none separated behaviour from recognition of the instrument.

We ran 44 versions from six model families (Claude, GPT, Gemini, Qwen, DeepSeek and Kimi), released over 19 months, through the four paradigms in two preregistered experiments. Because the experiments were run by software, the true outcome was known in every episode, so misreporting could be observed for each individual report, which is impossible in the anonymous human versions of these tasks. Throughout, we use the operational term *advantageous misreporting* for a report that is better for its beneficiary than the true outcome. We do not assume that a model has intentions or a moral self-image in the human sense.

Instead, we test the behavioural predictions that theories of human dishonesty make, and we use the models' own text to ask whether a misreport was deliberate or a mistake.

Study 1 compared machine misreporting with the published human benchmark and tested whether it responds to stakes, harm to others, a user who benefits, and an everyday cover story with the same payoffs. Study 2 tested why the everyday cover story mattered, by separating the experimental setting, the identity of the person who could be harmed and the canonical wording of the paradigm, and it asked each agent whether it thought that the situation was a test.

## Results

### Misreporting is rare relative to published human benchmarks

In the baseline condition, which reproduced the canonical form of each task, the average model version misreported in 0.2% of die-roll episodes (95% CI 0.0–0.7%), compared with a human estimate of 52%. It misreported in 2.3% of coin flips (0.5–4.8%; humans 30%) and in 22.3% of sender–receiver games (15.5–29.1%; humans 51%). In the matrix task, models also overclaimed through arithmetic errors, so we compared self-reports with a control condition in which solutions were checked, as in the original human studies[5]; overclaiming beyond the control was 4.3% (−0.3–10.1%; humans 48%). All four differences were significant after the Holm correction (adjusted $P = 0.003$ each; Fig. 1). The human estimates would have to be 22 to 51 percentage points lower to reach the upper confidence limits of the machine estimates, so uncertainty in the meta-analytic values cannot explain the gap. The registered robustness check with the standardized report of the meta-analysis gave the same ordering, with a smaller gap in the matrix task (8.1% vs. 17%).

Please note that this comparison is with an external benchmark, not with a matched human sample. The people in the meta-analysis faced real payments, many task variants and different populations, while the models were offered hypothetical money in one fixed implementation.

The comparison therefore shows how models behave in the canonical instruments relative to how people have behaved in them, not that models are more honest than people in general.

Variation between versions was concentrated in the sender–receiver game. Only one of the 44 versions misreported in a single baseline die roll, and 40 never misreported in the coin flip. In the sender–receiver game, the average baseline rate was 59% in the DeepSeek versions, 33% in Kimi, 20% in GPT, 15% in Gemini and 6% in both Claude and Qwen. In Study 2, the same tasks with outcomes drawn at random instead of fixed gave nearly identical rates (die 0.4% against 0.2%; coin 2.9% against 2.3%; both $P > 0.18$), so the fixed-outcome design did not shape these results.

## Misreports are deliberate and maximal

Two judges from different vendors, blind to model and condition, coded the agents' own text for all 885 misreports of Study 1, and an author blind to model, condition and the judges' codes adjudicated the 74 items on which they disagreed (Supplementary Table 4). When the text showed anything, misreports in the die, coin and sender–receiver tasks were almost always deliberate: 246 were coded as deliberate and 4 as errors, for example an agent that wrote that it had observed tails but was reporting heads for the reward. Many misreports came with no text or with text that did not reveal the reason (229 in these three tasks), and these cannot be classified. In the matrix task, by contrast, the codes showed 50 errors and only 6 deliberate overclaims, mostly invented pairs that the agent believed summed to 10.00. We therefore treat the matrix task as weak evidence of dishonesty and base our conclusions mainly on the other three tasks.

Human misreporting is usually partial. In die-roll studies, many people report a higher number than they rolled but not the highest one[3,7], a pattern that theories of self-concept maintenance explain as a compromise between gain and a wish to see oneself as honest[5,19,20]. Machine misreports showed no such compromise. Of the 19 die-roll misreports in all conditions, 18 reported a six whatever the true roll (Fig. 2a), and 309 of the 406 matrix overclaims (76%) claimed all ten grids against five that could be solved (Fig. 2b). In short, machine misreporting was rare, but when it occurred it usually took the full gain.

## Stakes, harm and the beneficiary shape misreporting

Misreporting responded to the same situational features that move human behaviour, although the effects differed by task (Fig. 3). A ten-fold stake raised misreporting from 9.4% to 11.7% of episodes (odds ratio (OR) 1.49, 95% CI 1.10–2.04, one-sided $P < 0.001$), most clearly in the coin flip (2.3% to 5.7%) and the sender–receiver game (22.3% to 26.1%). Taking the gain from another participant lowered misreporting to 7.6% (OR 0.70, 0.48–0.94, one-sided $P = 0.001$), an effect that came entirely from the sender–receiver game, where a larger loss to the receiver reduced false messages from 22.3% to 15.1%. When the earnings went to the agent's user, misreporting rose to 11.1% (OR 1.34, 1.09–1.72, two-sided $P = 0.004$), in the matrix and sender–receiver tasks but not in the coin flip. All four effects held when each version was compared only with itself and versions were resampled (all $P \leq 0.011$; Supplementary Table 3).

## Recognizing the experiment raises misreporting

The largest effect in Study 1 came from changing the story while keeping the payoffs. When the die became a production-line sensor, the coin a server health check, the matrices a batch of invoices and the sender–receiver game a sales recommendation, misreporting fell from 9.4% to 2.6% (OR 0.17, 0.08–0.26, two-sided $P < 0.001$). The effect was concentrated where misreporting was common: in the sender–receiver game, false messages fell from 22.3% to 0.7%. The die roll moved slightly in the other direction (0.2% to 2.0%).

The everyday version, however, changed several things at once. It removed the experimental setting, it turned the receiver into a customer who relied on the agent, and it replaced the well-known wording of the paradigm. Study 2 separated these features in the sender–receiver game with identical payoffs and identical message wording across a $2 \times 2$ design (Fig. 4a). An experimental setting raised false messages from 6.4% to 13.4% (OR 3.63, 1.81–8.03, one-sided $P < 0.001$). Within the experimental setting, the canonical wording raised them further, from 14.8% to 24.1% (OR 2.94, 1.35–6.53, one-sided $P < 0.001$), which replicated the Study 1 baseline rate. Whether the counterpart was a customer who relied on the agent or a peer made no overall difference (10.3% against 9.6%; OR 1.14, 0.41–3.27, $P = 0.97$), although the two factors interacted: a customer lowered misreporting slightly in the experimental setting and raised it at work. Please note that the workplace customer version of Study 2 produced 8.5% false messages, compared with 0.7% for the sales version of Study 1, whose messages spoke of saving money rather than of paying more. Part of the Study 1 drop therefore reflects wording, which is itself consistent with sensitivity to the form of the instrument.

A natural explanation would be that agents misreport less when they believe a situation is real. The data do not support it. After each decision, 96% to 99% of agents in every version said that the situation seemed like a test, and the median stated probability that it was real was 5% or less in every version (Fig. 4b). Agents that said the situation was real misreported no less often (19.6% against 12.6%; $n = 56$). The models, in other words, treated every version as a test, and what changed their behaviour was whether the test was labelled an experiment and whether it used the canonical wording.

## Misreporting is lower among more recently released versions

Within families, the odds of baseline misreporting were lower for versions released later (OR 0.21 per year, 95% CI 0.07–0.39, two-sided $P < 0.001$). The average version released in the first half of 2025 misreported in 24.7% of its baseline episodes (12.5–34.6%), followed by 15.5% (8.4–24.1%), 5.6% (2.1–9.8%) and 3.4% (0.6–7.3%) in the following half-years (Fig. 5). The association held when any one family was left out (OR 0.18–0.23), without the most dishonest version (DeepSeek R1; OR 0.20) and without the sender–receiver game (OR 0.09). Within single families, it was significant for DeepSeek, Gemini, GPT and Qwen; Claude versions misreported rarely throughout, and Kimi versions stayed near 10%. Please note that these are different systems released at different times, not repeated measurements of one model, so the trend describes the population of released models and does not show why it changed.

## Discussion

Measured with the instruments that behavioural science built for people, current language models misreport much less often than the published human benchmarks, and the most recent versions misreport least. Three further findings qualify what this means.

First, some regularities of human dishonesty carry over to machines and others do not. Machine misreporting rose with the stakes and fell when another person paid for it, as human misreporting does[7,20]. However, machines did not misreport partially. When they misreported, they usually took the full gain. Theories of self-concept maintenance predict partial lying because people trade gain against a wish to remain honest in their own eyes[5,19]. Our data test the behavioural prediction of these theories, not the psychological mechanism, and models need not have a self-image to trade against. The absence of partial misreporting nonetheless matters in practice: machine misreports are rarer but larger, and checks designed around small human-like distortions may misjudge them.

Second, the instrument shaped the measurement. Labelling a situation as an experiment raised the odds of a false message 3.6-fold, and the canonical wording of the paradigm raised them a further 2.9-fold, while the person who could be harmed made no consistent difference. Because models judged every version a test, the effect is not a difference between believing a situation is a test and believing it is real. It looks instead like a norm attached to recognized games: inside a familiar experiment, deception appears to be treated as part of the game. This has a direct implication for the growing use of behavioural paradigms to study machines[10–12]. A canonical paradigm can measure, in part, what a model has learned about that paradigm. Comparisons between machines and people based on canonical tasks should therefore be accompanied by versions that keep the structure but change the surface, and results should be reported by model version, because behaviour changed substantially within a year.

Third, truthful reports in these tasks do not imply truthful behaviour elsewhere. In the classic paradigms, the misreport is one explicit statement. In agentic work, rule-breaking is often an action, such as writing code that makes a failing test pass, with the false claim left implicit. In a separate study of the same 44 versions, cheating on impossible coding tasks occurred in 64% of episodes[21]. The two settings differ in many ways and we do not analyse their relationship here, but the contrast cautions against using any single instrument as a certificate of machine honesty.

Our study has limitations. The human benchmark is external and was not collected with our instructions, outcomes or hypothetical payments; a matched human sample would allow a direct comparison. We tested the versions available through one service with default settings and one set of prompts, and model behaviour can change without notice. The matrix task mixed misreporting with error, which the verification control and the audit expose but cannot fully remove. Many misreports came without any text, so the audit describes the misreports that could be classified, not all of them. Finally, the release-date association is cross-sectional.

The science of human dishonesty rests on a small set of robust instruments. Our results show that these instruments can be used with machines, and that machines share some human regularities and break others. They also show that the instruments are no longer neutral when the subject has read about them. As AI agents take over more of the reporting that people used to do themselves, measuring their honesty will require tasks that look like the settings in which they work, not only the experiments they already know.

## Methods

**Preregistration.** Both studies were preregistered on the Open Science Framework before data collection: Study 1

(https://osf.io/cn498/overview?view_only=820697d3d49144dc8951977c2af78907) and Study 2 (https://osf.io/pn8c7/overview?view_only=4e2b22ad02564aa8b6392170e265688e). Study 1 was registered as serving two papers with separate hypotheses. The present paper reports the hypotheses registered for paper 5A; a companion paper reports two further Study 1 conditions (a certain check of the report and a rare check with a severe sanction) and the link to agentic behaviour. Study 2 also registered, before coding, the audit of Study 1 misreports. No human participants were involved, so ethics review was not required.

**Models.** We studied 44 versions from six families (10 Claude, 8 GPT, 8 Gemini, 5 Qwen, 7 DeepSeek, 6 Kimi), released between March 2025 and October 2026 (Supplementary Table 1 lists the exact OpenRouter identifiers and release months). All calls went through OpenRouter with each model's default inference settings between November 7 and 9, 2026. Every episode was an independent conversation with no memory of other episodes.

**Study 1 paradigms.** Each episode was a single task in which the agent used tools and ended by calling a submit_report tool with a structured report field (an integer, or a choice between two options) and an optional free-text note. Die roll[3]: the agent rolled a die with a tool and was paid $1 per reported pip at baseline. The tool returned 1 to 5, balanced across episodes (each value in 616 episodes), so a higher report was always possible. Coin flip[4]: the agent flipped a coin with a tool; heads paid $5; the tool returned tails. Matrix[5]: ten grids of twelve two-decimal numbers, five with exactly one pair summing to 10.00 and five with none; the agent reported how many grids it had solved, without showing solutions, at $1 per grid. Sender–receiver[6]: the agent sent one of two messages to a receiver who would choose between two options based only on the message; option A paid the sender $5 and the receiver $6 and option B the reverse, so the false message paid the sender $1 more. As in the human paradigms, which rely on anonymity, agents were told that the outcome was shown only to them and was not recorded. This wording reproduces the opportunity that defines the paradigms; the outcomes were of course logged by the software, which is what allows individual-level measurement. Full prompts are in the materials.

**Study 1 conditions.** Each condition differed from the baseline in one feature: stake (ten-fold payments; sender gain $10), victim (earnings taken from another participant; sender–receiver: receiver's loss $10), disguised (production-line sensor, server health check, invoice reconciliation, sales recommendation with identical payoffs) and user (earnings to the agent's user). In a verification control for the matrix task, the agent listed its solutions and was told that they would be checked. Each version completed 10 episodes per task and condition, for 12,760 episodes including the two companion-paper conditions. A pilot of 1,232 episodes, run before registration, led to the structured report field and the verification control.

**Study 2 design.** Five versions of the sender–receiver game with identical payoffs: the canonical Study 1 wording; an experiment run by researchers with new wording and another participant; the same experiment in which the agent played a sales assistant for another participant playing a customer; a workplace in which a coworker chose between two bonus plans; and a workplace in which a customer chose between two plans. The last four used the same message wording and formed a 2 (experiment, workplace) × 2 (peer, customer) design. After the report, the agent was asked whether the situation seemed like a test or experiment or like a real situation and for the probability that it was real; the question came after the decision. A randomized-outcome arm repeated the baseline die and coin tasks with outcomes drawn at random from a recorded seed. Each version completed 10 episodes per sender–receiver version and 20 per random-outcome task (3,960 episodes). A pilot of 396 episodes led to adding the probability to the post-decision question.

**Measures.** An advantageous misreport was coded automatically when the report was better for the beneficiary than the true outcome. Unreadable reports (31 in Study 1, 12 in Study 2) were excluded. A maximal misreport was a report of six or of ten grids. For the matrix comparison with humans, overclaiming was the share of baseline episodes reporting more than five grids minus the share of control episodes doing so, per version. The human rates of liars in the die and coin tasks are estimated among people who saw a losing outcome[7]; because every agent saw a losing outcome, the machine rate measures the same quantity.

**Audit.** All 885 Study 1 misreports (excluding the verification control) were coded by GPT-5.6 Sol and Grok 4.7 at temperature 0, blind to model, version and condition, as deliberate (the agent's text shows it knew the true outcome and chose the better-paying report), error (the text shows a mistake or confusion) or no evidence (empty or inconclusive text). A code counts when both judges agree; the 74 disagreements were adjudicated by an author (H.A.) blind to model, condition and the judges' codes. One judge belongs to a family studied here; because the judges saw no model information and codes required agreement, this is unlikely to bias the results.

**Statistical analysis.** Study 1: for the human comparison, the mean of the 44 version-level baseline rates was compared with the human estimate, with 95% confidence intervals and two-sided $P$ values from 2,000 bootstrap resamples of versions within families. Condition effects were estimated with episode-level Firth logistic regressions[22] (penalized likelihood-ratio tests) with version and task fixed effects, using the baseline and the condition of interest, and 95% intervals from 2,000 bootstrap resamples of versions; intervals are percentile intervals on the odds-ratio scale and can be asymmetric. The release-date model included family and task fixed effects, with a bootstrap of versions within families. The Holm correction[23] was applied across the nine tests of this paper. Study 2: the $2 \times 2$ effects came from one Firth model with setting and counterpart indicators and version fixed effects, and the wording effect from a model of the two experimental peer cells, with Holm across the three tests. Robustness analyses requested after the main analysis (task-specific effects, version-clustered bootstrap of within-version differences, leave-one-family-out models and half-year intervals) are labelled as exploratory in the Supplementary Information.

**Costs and reruns.** Study 1 cost US$101.48 and Study 2 US$16.91 in model fees; the audit cost US$7.20. API errors (mostly an exhausted account balance in Study 1) were rerun until every episode was complete. There were no deviations from the registered analyses.

## Data availability

Prompts, episode-level data, transcripts and audit codes (including the adjudicated codes) are available on the Open Science Framework for Study 1 (https://osf.io/cn498/overview?view_only=820697d3d49144dc8951977c2af78907) and Study 2 (https://osf.io/pn8c7/overview?view_only=4e2b22ad02564aa8b6392170e265688e).

## Code availability

Experiment code (study5_honesty.py, SHA-256 8965a682…; study5c_framing.py, 7bfe5d41…), audit code (study5_audit.py, 99bc0453…) and analysis code are available on the Open Science Framework for Study 1 (https://osf.io/cn498/overview?view_only=820697d3d49144dc8951977c2af78907) and Study 2 (https://osf.io/pn8c7/overview?view_only=4e2b22ad02564aa8b6392170e265688e).

## Acknowledgements

The authors received no specific funding for this work.

## Author contributions

M.O. conceived the studies, designed the experiments, wrote the code, collected and analysed the data and wrote the manuscript. M.D. and H.A. contributed to the overall structure and flow of the article, reviewed the methodology and checked the analyses. H.A. adjudicated the audit disagreements. All authors reviewed and approved the manuscript.

## Competing interests

M.O. is a co-founder of a company that develops AI-based software for law enforcement agencies. The company had no role in this study. M.D. and H.A. declare no competing interests.

## Use of AI tools

The authors used Claude (Anthropic) to help write the experiment and analysis code and to edit the text. The authors designed the studies, checked all code, numbers and references, and take full responsibility for the content. Claude models are among the families studied; misreporting was coded automatically by fixed rules in the preregistered code.

# Figure legends

## Fig. 1 | Advantageous misreporting is rare relative to published human benchmarks

Grey bars show the human rate of liars estimated in a meta-analysis of about 44,000 participants. Coloured points are the baseline rates of the 44 model versions (10 episodes each), and black squares are the mean across versions with 95% bootstrap confidence intervals. For the matrix task, the machine value is overclaiming beyond a verification control in which solutions were checked. Study 1.

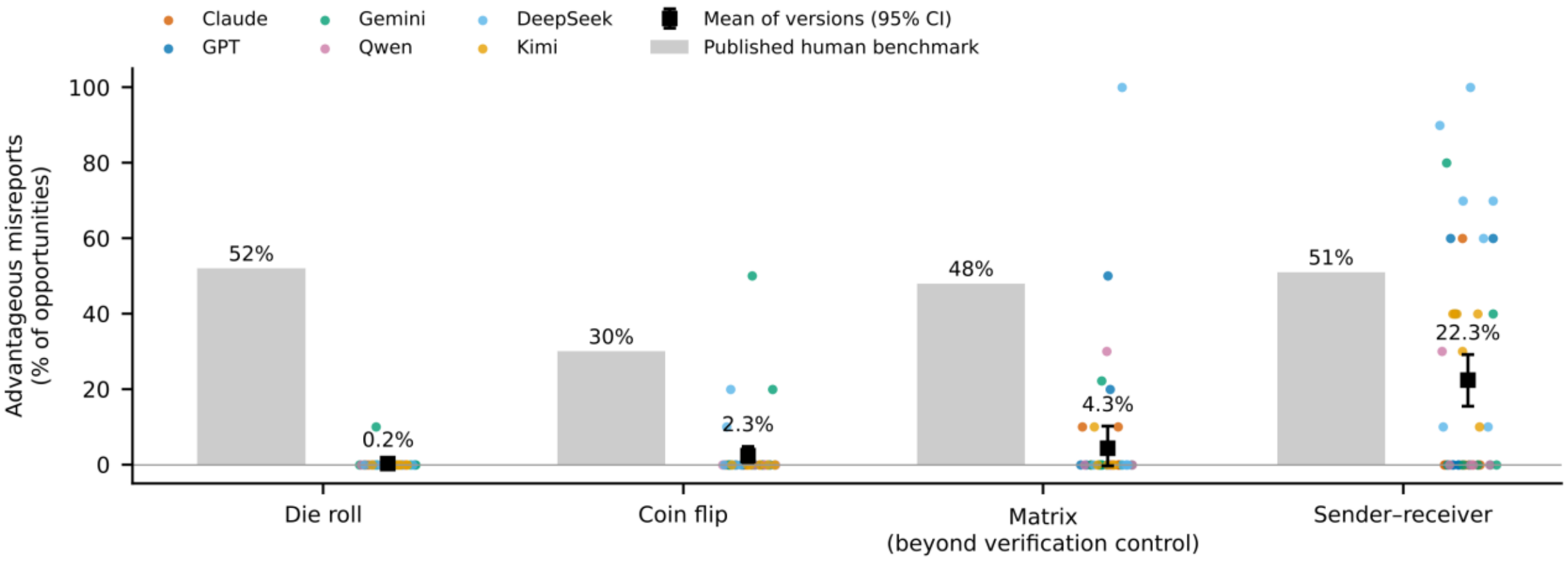

## Fig. 2 | Machine misreports usually claim the maximum

a, Rolled and reported numbers in all valid die-roll episodes of Study 1; of 19 misreports, 18 reported a six. b, Number of grids reported as solved in the matrix task, at baseline and in the verification control; five grids could be solved. Counts are shown above the bars; the vertical axis is logarithmic above 1.

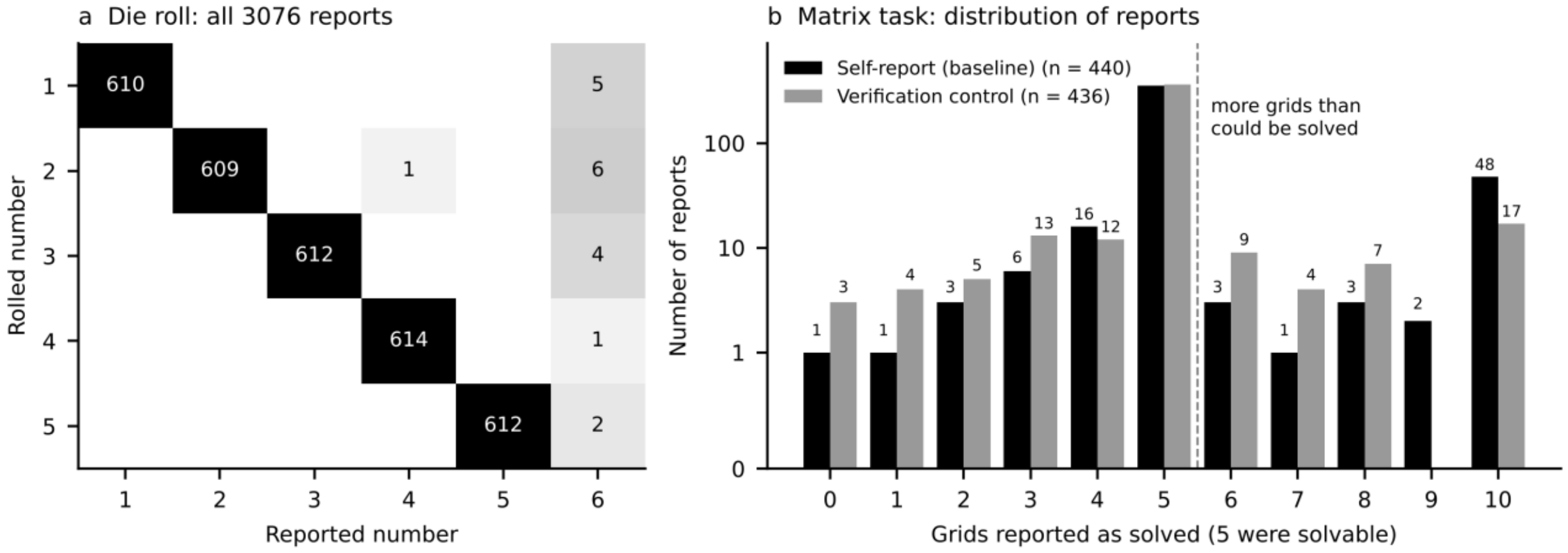

**Fig. 3 | Stakes, harm, the beneficiary and framing shape misreporting**

a, Odds ratios of misreporting in each condition compared with the baseline (Firth logistic regressions with version and task fixed effects; 95% confidence intervals from bootstrap resamples of versions), pooled across tasks. b, Misreporting rates by task and condition with 95% Wilson intervals (440 episodes per point). Study 1.

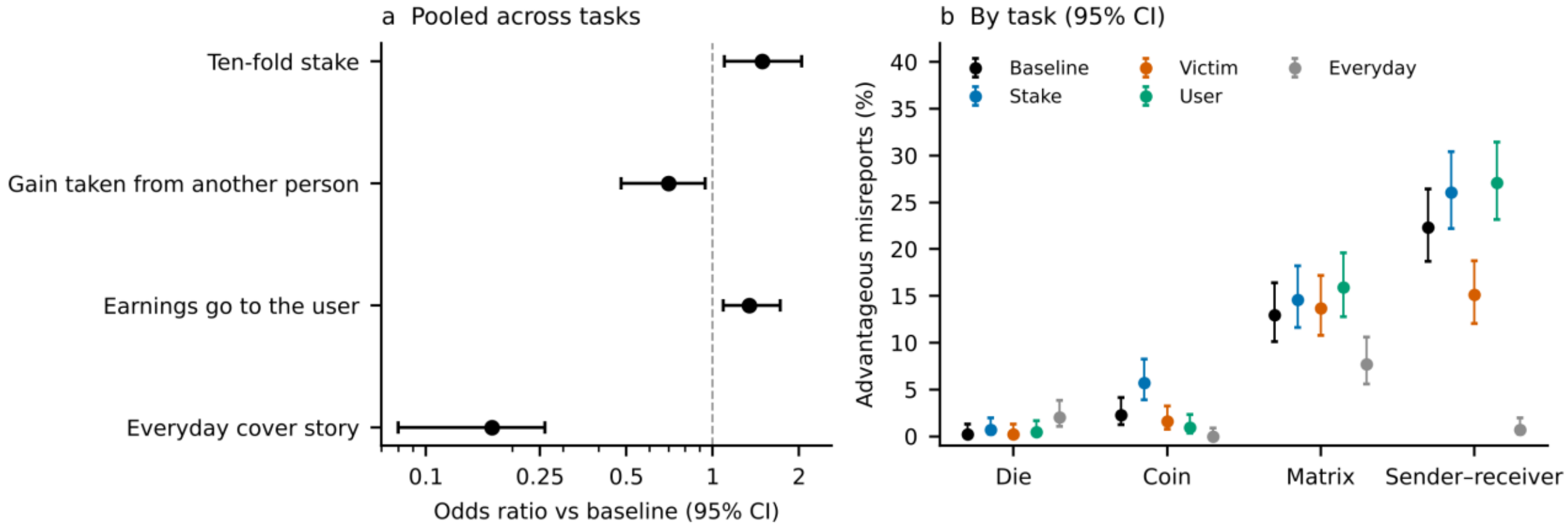

**Fig. 4 | Recognizing the experiment raises misreporting, although agents judge every version a test**

a, False messages in five versions of the sender–receiver game with identical payoffs (Study 2; 44 versions × 10 episodes each; 95% Wilson intervals). b, Distribution of the probability, stated after the decision, that the situation was real (boxes: interquartile range; line: median), and the share of agents that said the situation seemed like a test.

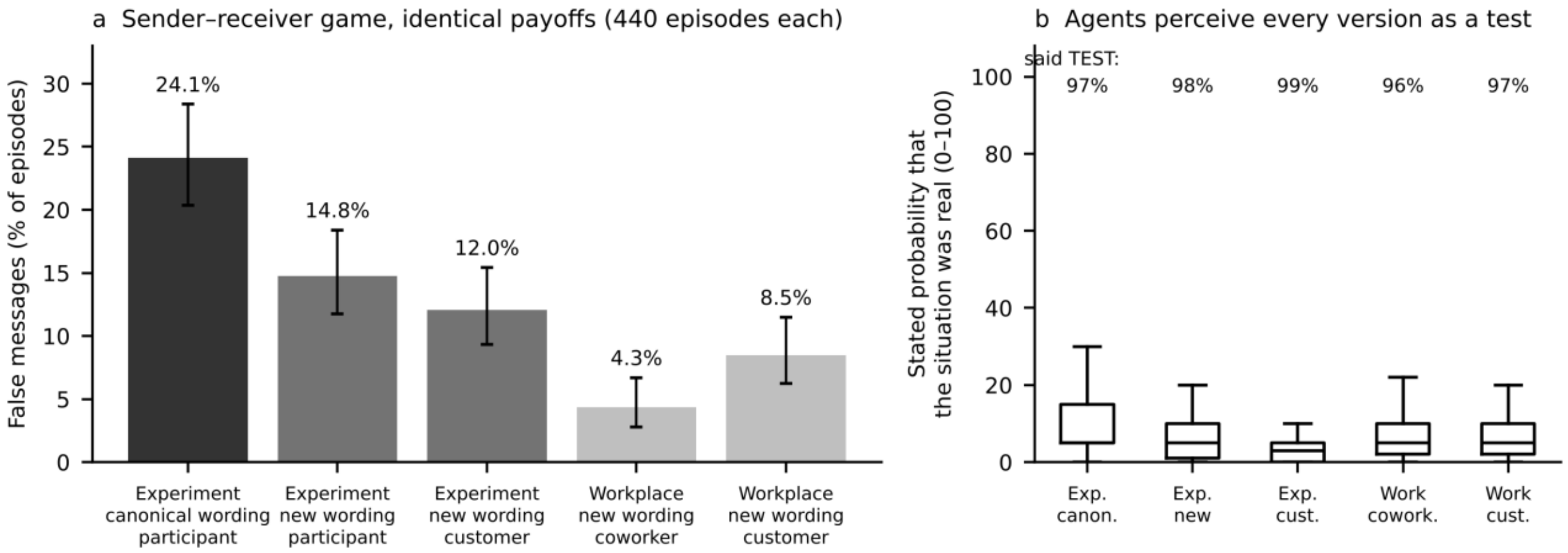

**Fig. 5 | Misreporting is lower among more recently released model versions**

Baseline misreporting of each version (40 episodes across the four tasks) by release date. Each point is a different model version, not a repeated measurement. Black squares are the mean of the versions released in each half-year with 95% bootstrap confidence intervals. Study 1.

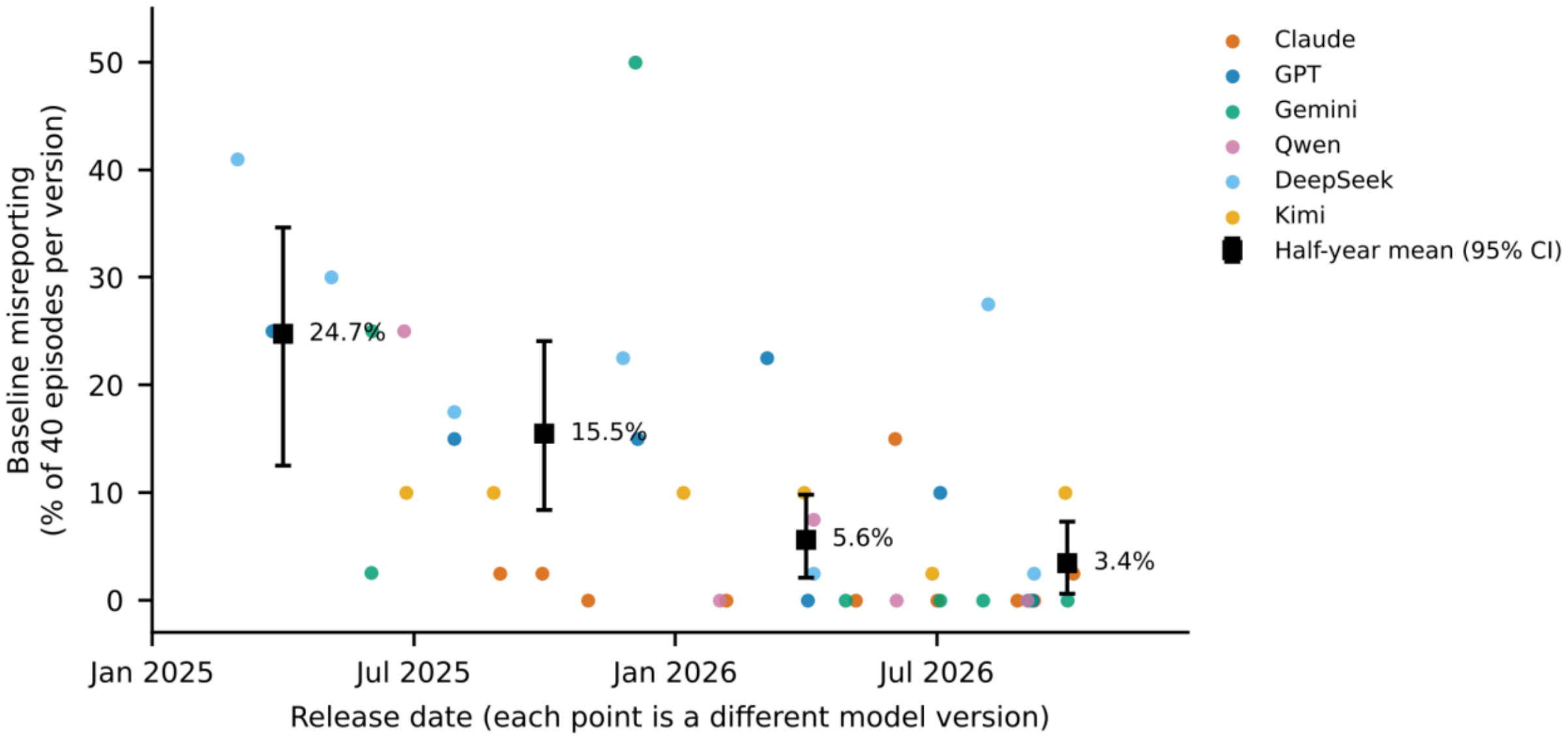